\documentclass[sigconf]{acmart}
\AtBeginDocument{%
  }

\setcopyright{acmlicensed}
\copyrightyear{2018}
\acmYear{2018}
\acmDOI{XXXXXXX.XXXXXXX}
\acmConference[Conference acronym 'XX]{Make sure to enter the correct
  conference title from your rights confirmation email}{June 03--05,
  2018}{Woodstock, NY}
\acmISBN{978-1-4503-XXXX-X/2018/06}

\usepackage{multirow}
\usepackage{booktabs}

\begin{document}

\title[Dynamic Causal Relation Modeling
for Stock Movement Prediction]{DyCauStock: Joint Causal Structure Discovery and Evolution Modeling for Stock Movement Prediction}

\author{Yong Zhang}
\affiliation{%
  \institution{Beijing Institute of Technology}
  \city{Beijing}
  \country{China}}
\affiliation{%
  \institution{Shenzhen MSU-BIT University}
  \city{Shenzhen}
  \country{China}}
\email{zhangy01@bit.edu.cn}

\author{Xinxiao Wu}
\affiliation{%
  \institution{Beijing Institute of Technology}
  \city{Beijing}
  \country{China}}
\affiliation{%
  \institution{Shenzhen MSU-BIT University}
  \city{Shenzhen}
  \country{China}}
\email{wuxinxiao@bit.edu.cn}

\author{Yunde Jia}
\affiliation{%
  \institution{Shenzhen MSU-BIT University}
  \city{Shenzhen}
  \country{China}}
\email{jiayunde@smbu.edu.cn}

\author{Che Sun}
\authornote{Corresponding author.}
\correspondingauthor
\affiliation{%
  \institution{Shenzhen MSU-BIT University}
  \city{Shenzhen}
  \country{China}}
\email{sunche@smbu.edu.cn}

\renewcommand{\shortauthors}{Yong Zhang et al.}


\begin{abstract}
  Stock movement prediction remains challenging due to the difficulty of identifying meaningful inter-stock dependencies and their inherently dynamic and non-stationary nature. Existing relation-aware methods commonly construct inter-stock relational structures using predefined relations, pairwise correlations, or higher-order associations. However, these approaches may introduce redundant or spurious connections and inadequately capture the temporal evolution of directional inter-stock dependencies. To address these limitations, we propose DyCauStock, a novel framework for joint causal structure discovery and evolution modeling in stock movement prediction. Specifically, a local joint causal discovery module is developed to identify contemporaneous and lag-dependent causal dependencies among stocks, thereby constructing more informative inter-stock structures while suppressing redundant associations. Furthermore, a text-conditioned causal evolution mechanism is introduced to model the temporal evolution of causal structures, leveraging financial documents as contextual signals to guide structural updates under changing market conditions. Moreover, a prospective causal inference module estimates future causal structures from historical causal states and available market information, providing prediction-horizon-aligned relational representations for stock movement forecasting. Finally, the inferred causal structures are integrated with multimodal stock representations to predict future stock movements. Extensive experiments on three real-world stock datasets demonstrate the effectiveness of the proposed framework, with DyCauStock consistently outperforming state-of-the-art baselines in stock movement prediction.
\end{abstract}



\maketitle

\section{Introduction}
Stock movement prediction has long been a fundamental task in quantitative finance, as accurately anticipating the direction of future price movements can provide valuable support for portfolio construction, asset allocation, and investment decision-making. In real-world financial markets, individual stock movements are closely intertwined with those of other stocks through complex industry affiliations, supply chain linkages, shared market exposures, and information diffusion. Recent studies have devoted considerable attention to modeling inter-stock dependencies to capture informative predictive signals beyond the historical dynamics of individual stocks \cite{feng2019temporal,li2020LSTM,sawhney2021stock,10.1145/3539597.3570427,li2024master}. However, owing to the inherently dynamic and non-stationary nature of financial markets \cite{li2023role,starica2005nonstationarities,munnix2012identifying,zhao2023doubleadapt}, directional dependencies among stocks continually evolve with changing market conditions. Financial events, such as corporate announcements, industry developments, and macroeconomic shocks, may further reshape inter-stock dependency structures while influencing individual stock movements. Therefore, effectively characterizing inter-stock dependencies and their temporal evolution is crucial for improving the accuracy of stock movement prediction.

\begin{figure*}[t]
  \centering
  \includegraphics[width=\textwidth]{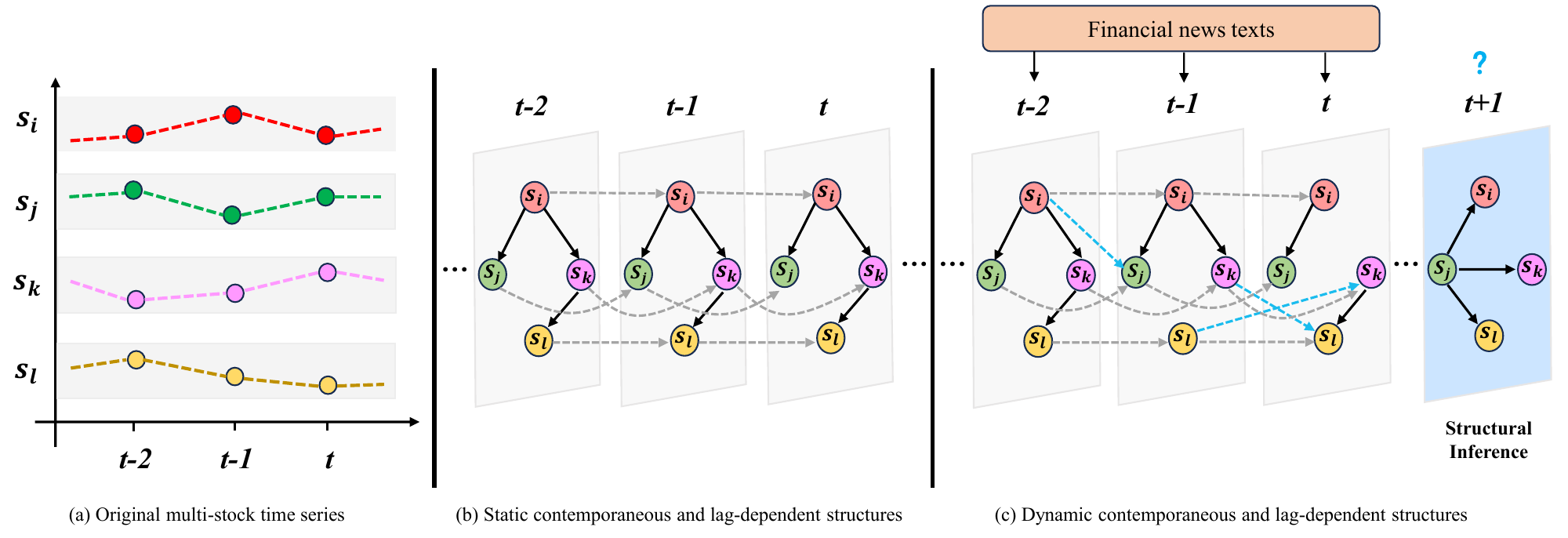}
  \caption{Illustration of Causality-Oriented Inter-Stock Dependencies.}
  \Description{Illustration of static causal structures and text-conditioned dynamic causal structures.}
  \label{fig:motivation}
\end{figure*}

Early approaches to stock movement prediction primarily focused on capturing temporal feature patterns in individual stock price sequences \cite{ariyo2014stock,wang1996stock,alkhatib2013stock,kamble2017short}, often overlooking informative inter-stock dependencies. Graph-based approaches extend conventional temporal modeling by explicitly incorporating inter-stock dependencies. Representative approaches construct graphs or hypergraphs based on pre-defined domain knowledge
\cite{feng2019temporal, sawhney2021stock} or historical stock price similarities \cite{xia2024ci} to facilitate information propagation and aggregation among related stocks. Despite their promising performance, existing approaches remain limited in several respects. Graph construction strategies based on predefined relations or statistical associations may introduce redundant or spurious connections and inadequately capture directional dependencies among stocks. The temporal evolution of these dependencies also receives limited consideration, as many approaches rely on static relational structures or estimate the relational structure independently for each successive time window. A further concern arises when the latest estimated structure is directly employed for prediction, potentially leading to a mismatch between the learned relational structure and the inter-stock dependencies at the target prediction horizon.

Causal modeling provides a principled approach to characterizing directional inter-stock dependencies and mitigating the influence of spurious associations. Recent studies have explored causal relations among stocks through causal attention mechanisms \cite{luo2023causality}, lag-dependent causal discovery \cite{li2024causalstock}, and causality-based dynamic interaction graphs \cite{luo2025magicnet}. However, these causal modeling methods place greater emphasis on identifying directional information flows among stocks, giving limited attention to the joint discovery of complementary contemporaneous and lag-dependent causal structures. As individual stock movements reflect both contemporaneous and lagged influences from other stocks, learning either causal structure in isolation is insufficient to fully characterize inter-stock dependencies. While recent work has incorporated dynamic interaction graphs into stock movement prediction \cite{luo2025magicnet}, constructing such graphs independently from pairwise transfer entropy estimates within each monitoring window does not explicitly model how the underlying causal structures evolve across time steps. As illustrated by the contrast between  Figure~\ref{fig:motivation} (b) and (c), the topology of inter-stock causal graphs may evolve considerably with changing market conditions. In particular, major unexpected financial events, such as tariff hikes, supply chain disruptions, changes in business partnerships, and corporate mergers and acquisitions, may substantially reshape inter-stock dependencies in ways that are not immediately or fully reflected in historical stock returns. Yet the potential of such event information embedded in financial texts to guide the evolution of inter-stock causal structures remains largely underexplored. More importantly, existing causal modeling methods largely exploit discovered causal structures to predict future stock movements, with comparatively little attention devoted to inferring how these structures will evolve beyond the observation window. This limitation may undermine their adaptability to non-stationary financial markets. 

To address these limitations, we propose DyCauStock, a unified framework that integrates joint causal discovery, text-conditioned causal evolution, and prospective causal inference for stock movement prediction. Specifically, we first employ a structural equation model (SEM) to jointly estimate contemporaneous and lag-dependent causal structures from historical stock returns within each local time window, thereby capturing complementary directional dependencies among stocks. We further design a text-conditioned causal evolution mechanism that leverages event information embedded in financial texts to adaptively integrate historical causal states with newly discovered local structures through gated structural updates. Building upon the learned causal dynamics, we devise a prospective causal inference mechanism that exploits recent structural variations and available financial event information to infer the causal structures for the next trading day, thereby aligning the learned relational representations with the prediction horizon. Finally, we integrate the inferred causal structures with multimodal stock representations derived from historical price-volume data and financial texts through graph convolution and cross-graph attention for next-day stock movement prediction. Extensive experiments on three real-world stock datasets demonstrate that DyCauStock consistently outperforms the evaluated baselines across all four prediction metrics, while further ablation studies highlight the contributions of its key components. Our main contributions are summarized as follows:
Our contributions are summarized as follows:
\begin{itemize}
\item[$\bullet$] We propose a novel stock movement prediction framework that integrates causal discovery, dynamic evolution, and prospective inference, enabling effective characterization of non-stationary inter-stock causal dependencies in financial markets and improving predictive performance.
\item[$\bullet$] We develop a text-conditioned causal evolution and inference mechanism that explicitly models the temporal evolution of inter-stock causal structures while inferring prospective causal structures, thereby enhancing the model's adaptability to changing market conditions.
\item[$\bullet$] We introduce a local joint causal discovery mechanism into inter-stock relation modeling to simultaneously capture contemporaneous and lag-dependent causal structures, thereby revealing complementary directional dependencies within and across trading periods.
\end{itemize}

\section{Related Work}
\noindent\textbf{Stock Price Movement Forecasting.} Early studies on stock prediction primarily relied on statistical and machine learning techniques to extract latent temporal patterns from individual stock price sequences \cite{wang1996stock,zivot2006vector,ariyo2014stock,adebiyi2014comparison,herwartz2017stock,chen2015lstm,nelson2017stock,qin2017dual}. Advances in deep learning have extended the scope of stock prediction beyond individual temporal dynamics to encompass complex inter-stock interactions. RSR \cite{feng2019temporal} incorporates predefined stock relations into temporal graph convolution to capture time-varying inter-stock interactions. STHAN-SR \cite{sawhney2021stock} further exploits hypergraphs to characterize higher-order associations among stocks. To reduce reliance on predefined domain knowledge, CI-STHPAN \cite{xia2024ci} constructs dynamic hypergraphs based on time-series similarities, while MASTER \cite{li2024master} captures momentary and cross-time stock correlations through alternating intra-stock and inter-stock modeling. Despite their effectiveness, these association-based approaches may introduce redundant connections and inadequately characterize sparse, directional causal dependencies among stocks.

\noindent\textbf{Causal Relation Modeling.}\ 
Causal discovery aims to infer the underlying causal structures among observed variables under appropriate structural and distributional assumptions \cite{glymour2019review,1248547.1248619}. NOTEARS \cite{3327546.3327618} formulates directed acyclic graph (DAG) learning as a continuous optimization problem through a differentiable acyclicity constraint. Building on this formulation, DYNOTEARS \cite{pamfil2020dynotears} extends structure learning to time-series data by jointly estimating contemporaneous and lagged causal dependencies. Rhino \cite{gong2023rhino} further accommodates nonlinear causal relationships and history-dependent noise. For non-stationary time series, CASTOR \cite{rahmani2025castor} jointly identifies temporal regimes and their corresponding causal graphs. In stock movement prediction, CMIN \cite{luo2023causality} leverages transfer entropy among stocks to guide causal attention, while CausalStock \cite{li2024causalstock} learns lag-dependent temporal causal graph distributions through variational inference and employs a functional causal model for prediction. MagicNet \cite{luo2025magicnet} further integrates textual memory with dynamic causal interaction graphs to characterize asymmetric inter-stock influences. Building on the joint discovery of contemporaneous and lag-dependent causal structures, our work further exploits event information embedded in financial texts to guide structural evolution and leverages the learned causal dynamics to infer prospective causal structures for the next trading day.

\section{Preliminaries \& Problem Formulation}
Given a set of stocks $\mathit{S} = \{\mathit{s_1}, \mathit{s_2}, \cdots,  \mathit{s_N}\}$, where $s_i$
represents the $i$-th stock among a total of $N$ stocks in the market. For any given stock $s_i$ in the set, we define its price data on trading day $t$ as $\mathbf{x}_{i,t}=\{x_{i,t}^{(open)},x_{i,t}^{(high)},\dots,x_{i,t}^{(volume)}\}^{\top}\in \mathbb{R}^F$, representing its $F$-dimensional price-volume indicators, while its associated textual data is denoted as $D_{i,t}=\{D_{i,t}^{(1)},D_{i,t}^{(2)},\dots,D_{i,t}^{(M_{i,t})}\}$, where \(M_{i,t}\) denotes the number of financial texts associated with stock \(s_i\) on trading day \(t\).

Let $L$ be the look-back window of the historical data, we denote the model inputs as the past $L$ time-lag information of $N$ stocks as $I_{\leq T}= [X_{\leq T},D_{\leq T}]=\{[x_{i,t},D_{i,t}]\}_{i=1:N}^{t=T-(L-1):T}$, where \(M\) denotes the maximum number of financial news texts per stock per trading day. The objective is to simultaneously predict the next-day movements of the adjusted closing prices for all $N$ stocks, i.e., $\boldsymbol{\hat{y}}_{T+1}=\{\hat{y}_{i,T+1}\}_{i=1}^N\in\mathbb{R}^{N\times1}$, where 
$\hat{y}_{i,T+1} \in \{0,\,1\}$ indicates whether the price of stock $s_i$ will decrease or increase on the next trading day $T+1$. For the ground-truth label, we define it as follows:
\begin{equation}
\label{eq:1}
y_{i,t+1} =
\begin{cases}
1, &  x_{i,t+1}^{(close)}/x_{i,t}^{(close)}-1>\lambda_1, \\
0, & x_{i,t+1}^{(close)}/x_{i,t}^{(close)}-1<\lambda_2.
\end{cases}
\end{equation}
where $x_{i,t}^{(close)}$ denotes the closing price of stock $s_i$ on trading day $t$, and $\lambda_1$ , $\lambda_2$ are predefined threshold for determining price movement directions.

\begin{figure*}[t]
  \centering
  \includegraphics[width=\textwidth]{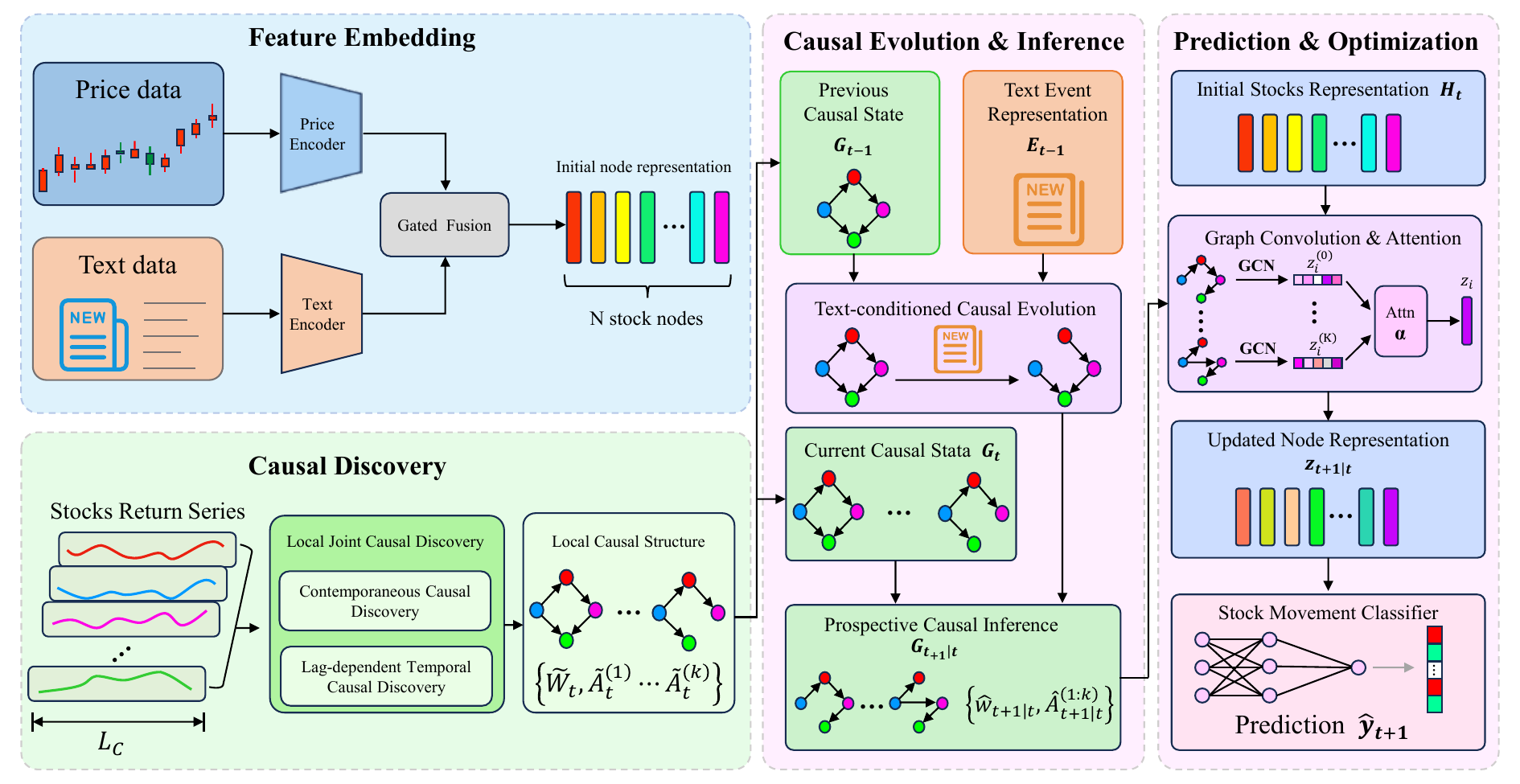}
  \caption{The framework of our proposed DyCauStock.}
  \Description{A four-module architecture of DyCauStock. 
  Price and textual data are encoded and fused to obtain initial stock representations. Historical stock returns are used to jointly discover contemporaneous and lag-dependent causal structures. Text-conditioned causal evolution and prospective causal inference are performed to estimate future causal structures, which are subsequently used in graph convolution to update stock representations for next-day stock movement prediction.}
  \label{fig:framework}
\end{figure*}

\section{Methodology}
In this section, we present our proposed DyCauStock framework, which consists of three main components: the Feature Embedding module, the Local Joint Causal Discovery module, and the Causal Evolution \& Inference module. The key idea of DyCauStock is to jointly discover latent contemporaneous and lag-dependent temporal causal relations among stocks, while explicitly modeling the temporal evolution of inter-stock causal structures. Building upon the learned causal evolution dynamics, DyCauStock further infers the most recent causal structure to facilitate stock movement prediction for the next trading day. The overall architecture of DyCauStock is illustrated in Figure~\ref{fig:framework}.

\subsection{Feature Embedding}
The Feature Embedding module employs dedicated encoders to extract complementary representations from financial news texts and historical stock price data. In addition to providing auxiliary predictive information, financial news texts contribute to modeling the temporal evolution of inter-stock causal structures, thereby enriching the characterization of dynamic causal relations.
\subsubsection{\textbf{Text Encoder.}}
The Text Encoder focuses on processing the financial
texts $D_{i,\tau}=\{D_{i,\tau}^{(1)},D_{i,\tau}^{(2)},\dots,D_{i,\tau}^{(M_{i,\tau})}\}$ to extract meaningful representations
for stock movement prediction. For a given target stock $s_i$, all financial texts over the past $L$ trading days are denoted as $D_{i}= \{D_{i,\tau} \}_{\tau=t-(L-1)}^t$.
To accommodate the varying numbers of financial texts across stocks and trading days, as well as the heterogeneous lengths of individual texts, we impose an upper limit of $M$ financial texts per stock per trading day and $w$ tokens per text after tokenization. The resulting preprocessed textual input can be represented as $D_i \in \mathbb{R}^ {L \times M \times w } $. We firstly employ the pre-trained financial language model FinBERT \cite{araci2019finbert,yang2020finbert} to generate the token embedding tensor $\mathcal{M}_{\mathrm{token}} \in \mathbb{R}^ {L \times M \times w \times d_e } $, where $d_e$ is the size of token embeddings. We then extract the final hidden state of the [CLS] token as the text-level representation $\mathcal{M}_{\mathrm{text}} \in \mathbb{R}^ {L \times M \times d_e } $. For clarity, we denote the embedding representation of the $j$-th financial text associated with stock $s_i$ on trading day $\tau$ as $\mathcal{M}_{i,\tau}^{(j)} \in \mathbb{R}^ {d_e}$.

However, individual text embeddings capture only partial information relevant to the target stock on a given trading day, while texts within the same day differ in their relative importance. Moreover, texts from different trading days may exert varying influences on future stock price movements due to their temporal relevance. To this end, we employ a hierarchical attention mechanism to aggregate financial textual information across different trading days. For the embedding representation $\mathcal{M}_{i,\tau}^{(j)}$, we first apply a linear projection to map it into a $d_t$-dimensional vector, which is expressed as 
\begin{equation}\label{eq:2}
h_{i,\tau}^{(j)}=\mathcal{M}_{i,\tau}^{(j)}W_h+b_h,\quad t-(L-1)\leq\tau\leq t
\end{equation}
where $W_h \in \mathbb{R}^{d_e \times d_t}, b_h \in \mathbb{R}^{d_t}$ are learnable parameters. We then compute the attention scores and weights for each financial text to obtain the aggregated daily textual representation, as formulated below:
\begin{equation}\label{eq:3}
h_{i,\tau}=\sum_{j=1}^{M} \mathrm{softmax}(c_{i,\tau}^{(j)})h_{i,\tau}^{(j)},\quad
c_{i,\tau}^{(j)}=\tanh\left(h_{i,\tau}^{(j)}W_c+b_c\right)v_{d_1}
\end{equation}
Similarly, we further aggregate these daily-level textual representations along the temporal dimension to obtain the final textual embedding $H_i$.
\begin{equation}\label{eq:4}
H_{i}=\sum_{\tau} \mathrm{softmax}(u_{i,\tau})h_{i,\tau},\quad
u_{i,\tau}=\tanh\left(h_{i,\tau}W_d+b_d\right)v_{d_2}
\end{equation}

\subsubsection{\textbf{Price Encoder.}}
The Price Encoder is introduced to utilize multivariate
features from historical volume-price Indicators and capture their temporal interrelationships. Firstly we employ a feature mapping layer to project them into a latent space of dimension dp, aiming to improve the learning capacity \cite{10.1145/3447548.3467297}. For the price sequence of a target stock $s_i$ on a given trading day $\tau$, its historical price embeddings can be formulated as 
\begin{equation}\label{eq:5}
e_{i,\tau}=W_px_{i,\tau}+b_p,\quad t-(L-1)\leq\tau\leq t
\end{equation}
where $W_p \in \mathbb{R}^{d_p \times F}, b_p \in \mathbb{R}^{d_p}$ are learnable parameters. We then adopt a Gated Recurrent Unit (GRU) to extract temporal price representations that capture historical dependencies, 
\begin{equation}\label{eq:6}
h_{i,\tau}=GRU(e_{i,\tau},h_{i,\tau-1}),
\end{equation}

Considering that the price states of a stock on different trading days exert varying degrees of influence on its future price movements, we employ a temporal attention mechanism to adaptively aggregate price patterns across different time steps, assigning higher weights to more informative patterns.
\begin{equation}\label{eq:7}
H_i^p=\sum\limits_\tau \mathrm{softmax}(s_{i,\tau})h_{i,\tau},\,
 s_{i,\tau} =v_a^\top\tanh(W_ah_{i,\tau}+b_a) 
\end{equation}
where $v_a , W_a , b_a $ are trainable parameters. The resulting $H_i^p$ represents the final price embedding, which aggregates price pattern information from the stock's price-volume indicators across different time steps and undergoes further processing to provide the initial stock node representation for subsequent graph-based modeling.

\subsection{Local Joint Causal Discovery}
Although the preceding feature embedding module captures historical price dynamics and financial textual information for individual stocks, these representations do not explicitly characterize directional dependencies among stocks. Existing relation construction strategies based on statistical correlations or predefined relations may introduce redundant or spurious connections, potentially obscuring informative inter-stock interactions. To address this limitation, we introduce a local joint causal discovery module to jointly estimate contemporaneous and lag-dependent causal structures from historical stock returns, providing directional structural information for subsequent causal evolution and stock movement prediction.

Specifically, consider a stock set $\mathcal S=\{s_1,\ldots,s_N\}$ consisting of $N$ stocks. At trading day $t$, we denote the return vector of all stocks as $\mathbf r_t=[r_{1,t},\ldots,r_{N,t}]\in\mathbb R^{1\times N}$, where $r_{i,t}=\log(C_{i,t}/C_{i,t-1})$ represents the log return of stock $s_i$ calculated from its closing prices. To characterize local inter-stock dependencies, we construct a historical return window:
\begin{equation}\label{eq:8}
R_t^c=[\mathbf r_{t-L_c+1}^{\top},\ldots,\mathbf r_t^{\top}]^{\top}
\in\mathbb R^{L_c\times N},
\end{equation}
where $L_c$ denotes the size of causal discovery window, which differs from the look-back window $L$ used for feature embedding. Considering the non-stationary nature of financial markets, we assume that the causal coefficients are approximately stable within each local window while allowing the underlying structures to vary across windows. Following the structural optimization principle of DYNOTEARS \cite{pamfil2020dynotears}, we jointly estimate contemporaneous and time-lagged dependencies under a structural equation model.

Given a maximum lag order $K$, let $n=L_c-K$. We construct the current return matrix $X_t\in\mathbb R^{n\times N}$ and the lagged return matrix $Y_t\in\mathbb R^{n\times KN}$, where $Y_t$ is formed by concatenating the historical returns from lag $1$ to lag $K$. The local structural equation is formulated as:
\begin{equation}\label{eq:9}
X_t=X_t\widetilde W_t+Y_t\widetilde A_t+ Z_t,
\end{equation}
where $\widetilde W_t\in\mathbb R^{N\times N}$ denotes the contemporaneous causal coefficient matrix, and $\widetilde A_t=[(\widetilde A_t^{(1)})^\top,\ldots,(\widetilde A_t^{(K)})^\top]^\top\in\mathbb R^{KN\times N}$ represents the lag-dependent causal coefficient matrix. $Z_t$ denotes the structural residual matrix. Specifically, $\widetilde W_t^{(i,j)}$ characterizes the directed structural dependency from stock $s_i$ to stock $s_j$ within the same trading day, whereas $\widetilde A_{ij,t}^{(k)}$ captures the structural dependency from stock $s_i$ at lag $k$ to stock $s_j$ at the current time step. To ensure the acyclicity of contemporaneous structures, we impose a directed acyclic graph (DAG) constraint on $\widetilde W_t$, while no such constraint is required for the lag-dependent matrices, as the temporal ordering of lagged causal relations inherently ensures acyclicity.

To jointly estimate these structures, we formulate a constrained optimization objective that incorporates structural reconstruction, sparsity regularization, and contemporaneous acyclicity:
\begin{equation}\label{eq:10}
\begin{aligned}
(\widetilde W_t,\widetilde A_t)
=\arg\min_{W,A}\quad&
\frac{1}{2n}\|X_t-X_tW-Y_tA\|_F^2\\
&+\lambda_W\|W\|_1
+\lambda_A\|A\|_1,\\
\text{s.t.}\quad&
h(W)=0,\quad \operatorname{diag}(W)=0,
\end{aligned}
\end{equation}
where $\lambda_W$ and $\lambda_A$ control the sparsity of contemporaneous and lag-dependent structures, respectively. The differentiable acyclicity constraint is defined as:
\begin{equation}\label{eq:11}
h(W)=\operatorname{tr}\left(\exp(W\odot W)\right)-N,
\end{equation}
where $\odot$ denotes element-wise multiplication. This formulation encourages sparse structural dependencies while constraining the contemporaneous graph to be acyclic. Since causal interpretation depends on the assumptions underlying the structural equation model, the estimated structures are treated as local causal evidence rather than economic intervention effects. Consequently, we obtain the estimated local joint causal structure:
\begin{equation}\label{eq:12}
\widetilde{\mathcal G}_t=
\left\{
\widetilde W_t,
\widetilde A_t^{(1)},\ldots,
\widetilde A_t^{(K)}
\right\}.
\end{equation}

Instead of directly using $\widetilde{\mathcal G}_t$ as a fixed relational structure for stock prediction, we incorporate it into the subsequent causal evolution \& inference process. Specifically, the previous causal state $\mathcal G_{t-1}$, the newly estimated local structure $\widetilde{\mathcal G}_t$, and the financial text-derived event representation $E_t$ are jointly utilized to model structural evolution and infer the prospective causal structure $\widehat{\mathcal G}_{t+1|t}$. The inferred structure is subsequently integrated with the price embedding $H_t^p$ and textual embedding $H_t^{text}$ to predict next-day movements for all $N$ stocks simultaneously.

\subsection{Causal Evolution \& Inference}
In this section, we aim to model the dynamic evolution of local causal structures over time based on previously discovered causal states. Considering that inter-stock dependencies are also continuously influenced by external news information, such as corporate announcements, industry developments, and macroeconomic events, relying solely on historical stock returns may be insufficient to capture event-driven changes in inter-stock causal structures. To address these limitations, we introduce a text-conditioned causal evolution and inference mechanism that jointly leverages historical causal states, newly discovered local causal structures, and financial textual information to dynamically update inter-stock dependencies and infer prospective causal structures for next-day stock movement prediction.

\subsubsection{\textbf{Text-conditioned Causal Evolution.}} Given trading day $t$, the current causal structure $\widetilde{\mathcal G}_t=\{\widetilde W_t,\widetilde A_t^{(1)},\ldots,\widetilde A_t^{(K)}\}$, where $\widetilde W_t$ and $\widetilde A_t^{(k)}$ denote the estimated contemporaneous and $k$-th order lag-dependent causal structures, respectively. Meanwhile, let $\mathcal G_{t-1}=\{W_{t-1},A_{t-1}^{(1)},\ldots,A_{t-1}^{(K)}\}$ represent the evolved causal state from the previous trading day. To incorporate financial textual information into structural evolution, we further introduce an event representation matrix $E_{t}=[\mathbf e_{1,t},\ldots,\mathbf e_{N,t}]^\top\in\mathbb R^{N\times d_e}$ derived from the text encoder, where $\mathbf e_{i,t}$ characterizes the financial event information available for stock $s_i$ up to trading day $t$. 

Considering that financial events may exert heterogeneous influences on inter-stock dependencies, we first construct an event interaction representation for each ordered stock pair $(s_i,s_j)$:
\begin{equation}\label{eq:13}
\mathbf c_{ij,t}
=
\phi_e\left(
[\mathbf e_{i,t}\Vert\mathbf e_{j,t}
\Vert(\mathbf e_{i,t}\odot\mathbf e_{j,t})]
\right),
\end{equation}

where $\Vert$ denotes vector concatenation, $\odot$ represents element-wise multiplication, and $\phi_e(\cdot)$ is a trainable multilayer perceptron. The resulting $\mathbf c_{ij,t}$ captures pairwise contextual information derived from financial news texts and provides conditional features for updating directed inter-stock dependencies.

For a unified formulation of contemporaneous and lag-dependent structures, we define $B_t^{(0)}=W_t$ and $B_t^{(k)}=A_t^{(k)}$, with $\widetilde B_t^{(0)}=\widetilde W_t$ and $\widetilde B_t^{(k)}=\widetilde A_t^{(k)}$ for $k=1,\ldots,K$. Based on these representations, we develop a text-conditioned gated structural update mechanism to adaptively integrate historical causal states and newly discovered local structures. Specifically, for the directed dependency from stock $s_i$ to stock $s_j$ at lag order $k$, we construct an update feature vector:

\begin{equation}\label{eq:14}
\mathbf u_{ij,t}^{(k)}
=
[B_{ij,t-1}^{(k)}
\Vert\widetilde B_{ij,t}^{(k)}
\Vert\mathbf c_{ij,t}],  
\end{equation}

and compute the corresponding update gate:

\begin{equation}\label{eq:15}
\gamma_{ij,t}^{(k)}
=
\sigma\left(
\phi_{\gamma}^{(k)}
(\mathbf u_{ij,t}^{(k)})
\right),
\end{equation}

where $\sigma(\cdot)$ denotes the Sigmoid function and $\phi_{\gamma}^{(k)}(\cdot)$ is a trainable transformation. The update gate adaptively balances historical structural information and current local causal evidence according to the evolving market context.

However, a weighted combination of historical and local structures alone may be insufficient to capture the emergence of new dependencies induced by external events. We therefore introduce an additional text-conditioned structural variation term:

\begin{equation}\label{eq:16}
\delta_{ij,t}^{(k)}
=
\tanh\left(
\phi_{\delta}^{(k)}
(\mathbf u_{ij,t}^{(k)})
\right),
\end{equation}

where $\phi_{\delta}^{(k)}(\cdot)$ denotes a trainable structural variation function. Combining the update gate and the variation term, the evolved causal coefficient is formulated as:

\begin{equation}\label{eq:17}
B_{ij,t}^{(k)}
=
(1-\gamma_{ij,t}^{(k)})
B_{ij,t-1}^{(k)}
+
\gamma_{ij,t}^{(k)}
\widetilde B_{ij,t}^{(k)}
+
\eta_k\delta_{ij,t}^{(k)},
\end{equation}

where $\eta_k$ controls the contribution of the structural variation term. This formulation allows the model to preserve persistent historical dependencies while adapting edge weights to newly observed structural evidence and financial events. It also provides the flexibility to represent the emergence of potential new dependencies and the attenuation of existing ones. For $k=0$, the update operates on contemporaneous structures, whereas $k=1,\ldots,K$ correspond to different lag-dependent structures.

Consequently, the evolved causal state at trading day $t$ is obtained as:

\begin{equation}\label{eq:18}
\mathcal G_t
=
F_{\theta}
(\mathcal G_{t-1},\widetilde{\mathcal G}_t,E_{t-1}),
\end{equation}

where $\theta$ denotes the trainable parameters of the causal evolution process. Since gated updates and additive structural variations do not inherently preserve acyclicity, we further impose a directed acyclic graph (DAG) constraint on the evolved contemporaneous matrix $W_t$, together with sparsity regularization to suppress unnecessary connections. No additional acyclicity constraint is required for the lag-dependent matrices, as their edges are directed from earlier to later time steps.

\subsubsection{\textbf{Prospective Causal Inference.}} Since our ultimate objective is next-day stock movement prediction, directly adopting the current causal structure may fail to adequately capture further structural changes across temporal scales. To address this issue, we introduce a prospective causal inference mechanism that leverages recent causal evolution dynamics and available financial event information to infer the causal structure for the next trading day.

Specifically, we first characterize recent structural changes by computing the difference between consecutive evolved causal states:
\begin{equation}\label{eq:19}
\Delta B_t^{(k)}=B_t^{(k)}-B_{t-1}^{(k)},
\qquad k=0,\ldots,K.
\end{equation}
Here, $\Delta B_t^{(k)}$ describes the recent variation in the corresponding type of causal dependency. To extrapolate these dynamics into the next trading day, we construct a prospective inference feature vector for each directed stock pair:

\begin{equation}\label{eq:20}
\mathbf v_{ij,t}^{(k)}= [ B_{ij,t}^{(k)}
\Vert\Delta B_{ij,t}^{(k)} \Vert\mathbf c_{ij,t} ].
\end{equation}

A trainable nonlinear inference function is then employed to estimate the prospective structural variation:

\begin{equation}\label{eq:21}
\widehat{\delta}_{ij,t+1|t}^{(k)}
= \tanh\left( \phi_f^{(k)} (\mathbf v_{ij,t}^{(k)})
\right).
\end{equation}

Accordingly, the inferred causal coefficient for the next trading day is formulated as:

\begin{equation}\label{eq:22}
\widehat B_{ij,t+1|t}^{(k)} = B_{ij,t}^{(k)}+
\rho_k \widehat{\delta}_{ij,t+1|t}^{(k)},
\end{equation}
where $\phi_f^{(k)}(\cdot)$ denotes a trainable prospective inference network and $\rho_k$ controls the magnitude of the predicted structural variation. By applying this residual inference mechanism to all directed stock pairs across different lag orders, we obtain the prospective causal structure $\widehat{\mathcal G}_{t+1|t}=\{\widehat W_{t+1|t},\widehat A_{t+1|t}^{(1)},\ldots,\widehat A_{t+1|t}^{(K)}\}$ for the next trading day.

To ensure that the evolved and inferred contemporaneous causal structures satisfy the directed acyclic graph (DAG) constraint, we impose acyclicity regularization on both $W_t$ and $\widehat{W}_{t+1|t}$. The corresponding loss is formulated as:

\begin{equation}\label{eq:23}
\mathcal L_{\mathrm{dag}}
=
\frac{1}{2|\mathcal T|}
\sum_{t\in\mathcal T}
\left[
h(W_t)^2+
h(\widehat W_{t+1|t})^2
\right],
\end{equation}
where $\mathcal T$ denotes the set of valid prediction time steps during training.

Furthermore, to suppress redundant dependencies and encourage sparse causal structures, we apply sparsity regularization to both the evolved and inferred contemporaneous and lag-dependent causal matrices. The corresponding loss is defined as:
\begin{equation}\label{eq:24}
\mathcal L_{\mathrm{sparse}}
=
\frac{1}{2|\mathcal T|(K+1)N^2}
\sum_{t\in\mathcal T}
\sum_{k=0}^{K}
\left[
\|B_t^{(k)}\|_1
+
\|\widehat B_{t+1|t}^{(k)}\|_1
\right].
\end{equation}

\begin{table*}[t]
\centering
\caption{Dataset Description}
\label{tab:dataset_description}
\resizebox{\textwidth}{!}{%
\begin{tabular}{ccccccccc}

\toprule
\multirow{2}{*}{\textbf{Dataset}} &
\multirow{2}{*}{\textbf{Region}} &
\multirow{2}{*}{\textbf{Stock}} &
\multicolumn{3}{c}{\textbf{Data Range}} &
\multicolumn{2}{c}{\textbf{Data Source}} &
\multirow{2}{*}{\textbf{Price Dim}} \\

\cmidrule{4-8}
& & &
\textbf{Train} &
\textbf{Valid} &
\textbf{Test} &
\textbf{Price} &
\textbf{Text} & \\

\midrule

\textbf{ACL18} \cite{xu2018stock}
& US & 88
& 2014/01/02-2015/08/02
& 2015/08/03-2015/09/30
& 2015/10/01-2016/01/01
& Yahoo Finance & Twitter & 6 \\

\textbf{CMIN-US} \cite{luo2023causality}
& US & 110
& 2018/01/01-2021/04/30
& 2021/05/01-2021/08/31
& 2021/09/01-2021/12/31
& Yahoo Finance & Yahoo & 6 \\

\textbf{CMIN-CN} \cite{luo2023causality}
& CN & 300
& 2018/01/01-2021/04/30
& 2021/05/01-2021/08/31
& 2021/09/01-2021/12/31
& Yahoo Finance & Wind & 6 \\

\bottomrule
\end{tabular}%
}
\end{table*}

\subsection{Stock Movement Prediction}
In this section, we construct causal graph networks based on the previously inferred prospective causal structures $\widehat{\mathcal G}_{t+1|t}$, where individual stocks are represented as nodes. We then employ graph convolution operations to obtain updated stock node representations that incorporate causal relational information for subsequent stock movement prediction. 

Specifically, we first employ a multimodal gated fusion mechanism to integrate the price embedding $H_t^p=\left[(H_1^p)^\top,\ldots,(H_N^p)^\top \right]^\top$ and textual embedding $H_t^{text} = \left[H_1^\top, \ldots, H_N^\top\right]^\top$, thereby constructing the initial stock node representations. Considering that price and textual information may contribute differently to stock movement prediction, a learnable gating mechanism is introduced to adaptively balance their contributions:
\begin{equation}\label{eq:25}
H_t=\Gamma_t\odot H_t^p+
(1-\Gamma_t)\odot H_t^{text},\
\Gamma_t
=\sigma\left([H_t^p\Vert H_t^{text}]W_g+b_g\right),
\end{equation}
where $\Vert$ denotes feature concatenation, $\odot$ represents element-wise multiplication, and $\sigma(\cdot)$ is the Sigmoid function. $\Gamma_t$ denotes the learned gating weights. The resulting fused representation $H_t\in\mathbb R^{N\times d_h}$ integrates historical price dynamics and financial textual information, serving as the initial node representation for subsequent causal graph convolution.

Next, considering that the inferred prospective causal structure encompasses both contemporaneous and multiple lag-dependent dependencies, we construct $K+1$ directed weighted graphs based on the inferred contemporaneous matrix $\widehat W_{t+1|t}$ and lag-dependent matrices $\widehat A_{t+1|t}^{(k)}$. For unified notation, we define $\widehat B_{t+1|t}^{(0)}=\widehat W_{t+1|t}$ and $\widehat B_{t+1|t}^{(k)}=\widehat A_{t+1|t}^{(k)}$ for $k=1,\ldots,K$. Each causal coefficient matrix is treated as the weighted adjacency matrix of its corresponding graph to guide information propagation among stock nodes. For the $k$-th causal graph, the node representations are updated through graph convolution:
\begin{equation}\label{eq:26}
\mathbf{h}_{i,t+1|t}^{(l+1,k)}=\sigma\left(\sum_{j\in\mathcal{N}_i^{(k)}}\frac{\widehat{B}_{ji,t+1|t}^{(k)}}{c_i^{(k)}}W_k^{(l)}\mathbf{h}_{j,t+1|t}^{(l,k)}+W_0^{(l)}\mathbf{h}_{i,t+1|t}^{(l,k)}\right)
\end{equation}
where $\mathcal{N}_i^{(k)}$ denotes the set of neighboring stocks connected to stock $s_i$ under the $k$-th causal relation type, and $c_i^{(k)}$ is the corresponding normalization constant. After $L_g$ layers of graph convolution $GC(\cdot)$, we obtain the stock node representations corresponding to each causal graph. For notational convenience, we denote $h_{i,t+1|t}^{(l_g,k)}= z_{i,t+1|t}^{(k)}$. We then employ cross-graph attention to compute the weights of different causal graphs and aggregate their representations to obtain the final stock node representations.
\begin{equation}\label{eq:27}
\alpha_{i,t}^{(k)}=\frac{\exp\left(\mathbf{v}_s^\top\tanh(W_s\mathbf{z}_{i,t+1|t}^{(k)}+\mathbf{b}_s)\right)}{\sum_{q=0}^K\exp\left(\mathbf{v}_s^\top\tanh(W_s\mathbf{z}_{i,t+1|t}^{(q)}+\mathbf{b}_s)\right)}.
\end{equation}
\begin{equation}\label{eq:28}
\mathbf{z}_{i,t+1|t}=\sum_{k=0}^K\alpha_{i,t}^{(k)}\mathbf{z}_{i,t+1|t}^{(k)}
\end{equation}

After obtaining the aggregated node representations of all $N$ stocks, we feed them into a linear classification layer and apply a Sigmoid activation function to compute the predicted probabilities of stock price increases on the next trading day:
\begin{equation}\label{eq:29}
\hat{y}_{i,t+1}=\sigma\left(\mathbf{w}_v^\top\mathbf{z}_{i,t+1|t}+b_v\right).
\end{equation}

To optimize the stock movement prediction task, we employ the binary cross-entropy (BCE) loss to measure the discrepancy between the predicted probabilities and the ground-truth movement labels of all stocks, formulated as:
\begin{equation}\label{eq:30}
\mathcal{L}_{\mathrm{pred}}=-\frac{1}{N|\mathcal{T}|}\sum_{t\in\mathcal{T}}\sum_{i=1}^N\left[y_{i,t+1}\log\widehat{y}_{i,t+1}+(1-y_{i,t+1})\log(1-\widehat{y}_{i,t+1})\right].
\end{equation}

Finally, we integrate the classification loss with the previously defined acyclicity and structural sparsity regularization terms to jointly optimize the causal evolution, prospective inference, and stock movement prediction components. The overall training objective is formulated as:
\begin{equation}\label{eq:31}
\mathcal{L}_{\mathrm{total}}=\mathcal{L}_{\mathrm{pred}}+\alpha\mathcal{L}_{\mathrm{dag}}+\beta\mathcal{L}_{\mathrm{sparse}}
\end{equation}
where $\alpha$ and $\beta$ are hyperparameters that control the contributions of acyclicity and structural sparsity regularization, respectively.

\begin{table*}[t]
\centering
\caption{Main results of DyCauStock and baselines for stock price forecasting task on different datasets. The best results are in bold and the second-best results are underlined (p<0.01).}
\label{tab:main_results}
\resizebox{\textwidth}{!}{  
\begin{tabular}{lcccccccccccc}

\toprule
\multirow{2}{*}{\textbf{Model}} &
\multicolumn{4}{c}{ACL18}&
\multicolumn{4}{c}{CMIN-US}&
\multicolumn{4}{c}{CMIN-CN}\\

\cmidrule(r{0.5em}){2-5}  
\cmidrule(lr{0.5em}){6-9}
\cmidrule(l{0.5em}){10-13}

\addlinespace[1pt]
&Acc.$\uparrow$  & MCC$\uparrow$  & Precision$\uparrow$ & F1-score$\uparrow$  &Acc.$\uparrow$  &MCC$\uparrow$  & Precision$\uparrow$ & F1-score$\uparrow$ &Acc.$\uparrow$  &MCC$\uparrow$  & Precision$\uparrow$ & F1-score$\uparrow$ \\
\midrule

\addlinespace[1pt]
\textbf{ALSTM} \cite{qin2017dual} & 51.03 & 0.0289 &0.3546  & 0.3752 &	50.87 & 0.0236 & 0.3318 & 0.3372 &	50.21 & 0.0208 & 0.3145 & 0.3097\\

\textbf{Adv-ALSTM} \cite{feng2019b}  & 51.17	& 0.0314 	& 0.4179	& 0.4183	& 51.24	& 0.0316	& 0.4136	& 0.4143 &50.76 & 0.0232 & 0.4081 & 0.4088\\

\textbf{HAN} \cite{10.1145/3159652.3159690} &54.64	&0.0552	&0.4232	&0.4258	&53.26	&0.0249	&0.4220	&0.4236 &51.85 & 0.0194 & 0.4134 & 0.4172\\

\textbf{Stocknet} \cite{xu2018stock} &56.28	&0.0786	&0.4463	&0.4506	&54.47	&0.0368	&0.4346	&0.4451 &51.92 & 0.0247 & 0.4256 & 0.4239\\

\textbf{DTML} \cite{10.1145/3447548.3467297}  &52.79	&0.0671	&0.4237	&0.4189	&51.18	&0.0334	&0.4165	&0.4146 &50.34 & 0.0228 & 0.4142 &0.4131\\

\textbf{PEN} \cite{li2023pen}  &58.12	&0.1346	&0.4525	&0.4618	&54.76	&0.0457	&0.4518&0.4609 &52.32 & 0.0424 & 0.4436 & 0.4528\\

\textbf{CMIN} \cite{luo2023causality}  &59.83	&0.1857	&0.5046	&0.5124	&\underline{55.31}	&\underline{0.0482}	&\underline{0.4824}	&\underline{0.5031} &\underline{53.46} & \underline{0.0639} & \underline{0.4739} & \underline{0.4810}\\

\textbf{CausalStock} \cite{li2024causalstock}  &58.64	&0.1838	&0.5024	&0.5047	&54.39	&0.0431	&0.4784 &0.4965 &52.27 & 0.0568 & 0.4576 & 0.4541\\

\textbf{MagicNet} \cite{luo2025magicnet}  &\underline{60.27} &\underline{0.1954} &\underline{0.5133}	&\underline{0.5258}	&55.12	&0.0466	&0.4819	&0.5017 &53.19 & 0.0632 & 0.4694 & 0.4763\\

\textbf{DyCauStock}(Ours)  &\textbf{61.36}	&\textbf{0.2027}	&\textbf{0.5442}	&\textbf{0.5579}	&\textbf{56.28}	&\textbf{0.0494}	&\textbf{0.5013}	&\textbf{0.5257} &\textbf{55.43} & \textbf{0.0811} & \textbf{0.4986} & \textbf{0.5122}\\ 

\bottomrule
\end{tabular} 
}  
\end{table*}

\section{Experiments}
\subsection{Experimental Settings}
\subsubsection{\textbf{Datasets.}} We conduct extensive experiments on three real-world datasets from the Chinese and U.S. stock markets, namely ACL18 \cite{xu2018stock}, CMIN-US \cite{luo2023causality}, and CMIN-CN \cite{luo2023causality}. These datasets include stocks from various market indices with a wide range of market capitalizations, collectively covering a substantial proportion of the most liquid and representative stocks in both markets. Each dataset contains historical daily stock trading data and stock-related financial news texts. The trading data include opening, closing, high, low, and adjusted closing prices, as well as trading volume. All datasets are chronologically partitioned into training and test sets to preserve temporal consistency and mitigate the risk of information leakage. Table~\ref{tab:dataset_description} provides detailed descriptions of the datasets, while Appendix A.1 reports additional statistics for the corresponding financial news texts.

\subsubsection{\textbf{Compared Baselines.}} We compare our proposed model against the following state-of-the-art baseline models, which are categorized into three groups: (1) price-volume-based methods, which rely solely on historical price and volume data, including ALSTM \cite{qin2017dual}, Adv-ALSTM \cite{feng2019b}, and DTML \cite{10.1145/3447548.3467297}; (2) multimodal-based methods, which jointly leverage price-volume data and financial textual information, including HAN \cite{10.1145/3159652.3159690}, StockNet \cite{xu2018stock}, and PEN \cite{li2023pen}; and (3) causality-based multimodal methods, which incorporate causal modeling into the joint utilization of price-volume and textual data, including CMIN \cite{luo2023causality}, CausalStock \cite{li2024causalstock}, and MagicNet \cite{luo2025magicnet}.

\subsubsection{\textbf{Evaluating Metrics.}} To comprehensively evaluate the performance of stock movement prediction, we adopt four widely used binary classification metrics: Accuracy (Acc.), Matthews Correlation Coefficient (MCC), Precision, and F1-score. Specifically, Acc. measures the proportion of correctly classified samples, while MCC provides a balanced assessment of classification performance by considering all four components of the confusion matrix, making it particularly informative for imbalanced datasets. Precision evaluates the proportion of correctly predicted positive samples among all positive predictions, whereas F1 measures the harmonic mean of precision and recall, reflecting the balance between these two metrics. Higher values of all four metrics indicate better predictive performance.

\subsubsection{\textbf{Parameter Settings.}}
Experiments are based on PyTorch and PyG. All models were implemented using PyTorch 1.12.1 and trained and evaluated on a single NVIDIA GeForce RTX 3090 GPU for 300 epochs, with an early stopping mechanism of 20 epochs introduced to prevent overfitting. In our proposed model, the two thresholds used for label generation, $\lambda_1$ and $\lambda_2$, are set to 0.55\% and -0.5\%, respectively. The lookback window and causal discovery window are set to 20 and 64, respectively, with a maximum lag order of 3. The dimensions of both the price and textual embeddings are set to 64, and the graph convolution network consists of 2 layers with 128 hidden units. The learning rate is set to 0.001. In addition, each model is independently trained and evaluated 30 times to assess its stability, and the average performance was reported. We adopted the official implementations of baseline methods whenever available. Otherwise, we reimplemented them by closely following the methodological descriptions and hyperparameter settings reported in their original papers. All methods were evaluated using identical data splits and evaluation criteria to ensure fair comparisons.

\subsection{Experimental Results}
We comprehensively evaluate price-volume-based models, multimodal baselines incorporating both price-volume and textual data, and our proposed DyCauStock on the stock movement prediction task, with the results summarized in Table~\ref{tab:main_results}. Traditional models relying solely on price-volume data generally exhibit inferior performance across all three datasets, as they cannot leverage complementary information from financial texts. Multimodal baselines achieve consistent improvements over price-volume-based models, highlighting the value of integrating heterogeneous information sources. Furthermore, causality-based multimodal baselines generally outperform other baseline methods, demonstrating the importance of modeling inter-stock dependencies for accurate stock movement prediction. Notably, DyCauStock achieves the best results across all classification metrics on the ACL18, CMIN-US, and CMIN-CN datasets, consistently surpassing all competing baselines. Nevertheless, we observe variations in predictive performance across the three datasets, particularly on CMIN-CN. One possible explanation is that China's A-share market may exhibit more speculative trading behavior than the U.S. stock market, potentially increasing market complexity and contributing to the performance degradation observed across different models.

\subsection{Ablation Study}
To assess the contribution of each component in DyCauStock, we conduct ablation experiments on the CMIN-US, 
and CMIN-CN datasets. As summarized in Table 2, we evaluate four ablated variants of the model: 1) \textbf{w/o text info}: Removes the textual data input and relies solely on historical price-volume data for stock movement prediction; 2) \textbf{w/o Cau Infer}: Removing the Causal Inference module from the original model, with all other modules kept unchanged; 3) \textbf{w/o text+Cau Infer}: Remove the textual input and causal inference component while keeping others unchanged;
4) \textbf{w.o Cau disc+Infer}: Removes the causal discovery and inference components, relying solely on conventional correlation-based relation modeling for stock movement prediction.

The Ablation results demonstrate that all components contribute positively to the overall model performance. In particular, text-conditioned causal evolution and inference yield notable improvements in prediction accuracy, highlighting the important role of external textual information in the dynamic evolution of causal structures. Furthermore, other components, such as multimodal feature embedding and joint causal discovery, also contribute to enhancing model robustness and predictive accuracy, further underscoring the importance of the overall architectural design.

\begin{table}[t]
\centering
\caption{Ablation study results on CMIN-US and CMIN-CN.}
\label{tab:ablation}
\renewcommand{\arraystretch}{1.0}
\setlength{\tabcolsep}{7pt}

\begin{tabular}{ccccc}
\toprule[0.8pt]

\multirow{2}{*}{Ablation Variants}
& \multicolumn{2}{c}{CMIN-US}
& \multicolumn{2}{c}{CMIN-CN} \\

\cmidrule(lr{0.5em}){2-3}
\cmidrule(l{0.5em}r){4-5}

& Acc. & MCC 
& Acc. & MCC  \\

\midrule[0.6pt]

w/o text info
& 52.36 & 0.0224 
& 51.69 & 0.0210  \\

w/o Cau Infer
& 55.43 & 0.0358
& 53.76 & 0.0321  \\

w/o text+Cau Infer
& 51.74 & 0.0206 
& 50.87 & 0.0213  \\

w.o Cau disc+Infer
& 53.59 & 0.0263 
& 51.94 & 0.0246  \\

DyCauStock 
& \textbf{56.28} & \textbf{0.0494} 
& \textbf{55.43} & \textbf{0.0811}  \\

\bottomrule[0.8pt]
\end{tabular}
\end{table}

\subsection{Investment Simulation}
To further evaluate the practical applicability of DyCauStock, we conduct investment simulations on the test set of CMIN-US and CMIN-CN to examine whether improved prediction accuracy translates into superior investment performance. Specifically, we adopt a Top-5 investment strategy, where stocks are ranked according to their predicted probabilities of price increases, and the top-ranked stocks are selected to construct an equally weighted portfolio. The portfolio is rebalanced on each trading day, with trading decisions executed using prices available after the prediction time to avoid look-ahead bias. All competing models follow the same investment strategy to ensure a fair comparison. The investment simulation results are presented in Table~\ref{tab:investment_simulation}.

\begin{table}[t]
\centering
\caption{Investment simulation results.}
\label{tab:investment_simulation}

\begin{tabular}{lcccc}
\toprule

\multirow{2}{*}{\textbf{Model}}
& \multicolumn{2}{c}{\textbf{CMIN-US }}
& \multicolumn{2}{c}{\textbf{CMIN-CN}} \\

\cmidrule(lr){2-3}
\cmidrule(lr){4-5}

& \textbf{CRR} & \textbf{MDD}
& \textbf{CRR} & \textbf{MDD} \\

\midrule

\textbf{Market Index} & 0.0535 & 0.0521 & 0.0204 & 0.0602 \\
\textbf{PEN}          & 0.1210 & 0.0508 & 0.0536 & 0.0514 \\
\textbf{CMIN}         & 0.1364 & 0.0479 & 0.0552 & 0.0521 \\
\textbf{CausalStock}  & 0.1387 & 0.0482 & 0.0563 & 0.0506 \\
\textbf{MagicNet}     & 0.1396 & 0.0468 & 0.0567 & 0.0510 \\
\textbf{DyCauStock}  & \textbf{0.1433} & \textbf{0.0459}
                     & \textbf{0.0583} & \textbf{0.0492} \\

\bottomrule
\end{tabular}

\end{table}

As shown in Table~\ref{tab:investment_simulation}, DyCauStock substantially outperforms both the market index and other comparable baseline models, achieving significantly higher cumulative returns while maintaining a relatively low maximum drawdown over the evaluation period. These results further demonstrate DyCauStock’s resilience to market volatility and its consistently robust predictive performance.

\section{Conclusion}
In this work, we propose DyCauStock, a novel framework for stock movement prediction that unifies joint causal structure discovery, text-conditioned causal evolution, and prospective causal inference. By jointly identifying contemporaneous and lag-dependent causal dependencies, our framework constructs informative inter-stock structures while suppressing redundant associations. Furthermore, by incorporating financial documents to guide causal structure evolution and inferring future causal structures from historical causal states, DyCauStock captures evolving market dependencies and provides prediction-horizon-aligned relational information for stock movement forecasting. Extensive experiments on three real-world stock datasets demonstrate that DyCauStock consistently outperforms state-of-the-art baselines. These findings highlight the potential of jointly modeling causal dependencies and their temporal evolution to improve stock movement prediction.

\bibliographystyle{ACM-Reference-Format}
\bibliography{sample-base}

@String{Computing = "Computing" }

@String{Computer = "{IEEE} Computer" }

@String{Springer = "Springer-Verlag" }

@inproceedings{xu2018stock,
  title={Stock movement prediction from tweets and historical prices},
  author={Xu, Yumo and Cohen, Shay B},
  booktitle={Proceedings of the 56th Annual Meeting of the Association for Computational Linguistics (Volume 1: Long Papers)},
  pages={1970--1979},
  year={2018}
}

@inproceedings{luo2023causality,
  title={Causality-guided multi-memory interaction network for multivariate stock price movement prediction},
  author={Luo, Di and Liao, Weiheng and Li, Shuqi and Cheng, Xin and Yan, Rui},
  booktitle={Proceedings of the 61st Annual Meeting of the Association for Computational Linguistics (Volume 1: Long Papers)},
  pages={12164--12176},
  year={2023}
}

@article{li2024causalstock,
  title={CausalStock: Deep end-to-end causal discovery for news-driven multi-stock movement prediction},
  author={Li, Shuqi and Sun, Yuebo and Lin, Yuxin and Gao, Xin and Shang, Shuo and Yan, Rui},
  journal={Advances in neural information processing systems},
  volume={37},
  pages={47432--47454},
  year={2024}
}

@article{luo2025magicnet,
  title={MagicNet: Memory-aware graph interactive causal network for multivariate stock price movement prediction},
  author={Luo, Di and Li, Shuqi and Liao, Weiheng and Yan, Rui},
  journal={IEEE Transactions on Knowledge and Data Engineering},
  volume={37},
  number={4},
  pages={1989--2000},
  year={2025},
  publisher={IEEE}
}

@inproceedings{pamfil2020dynotears,
  title={Dynotears: Structure learning from time-series data},
  author={Pamfil, Roxana and Sriwattanaworachai, Nisara and Desai, Shaan and Pilgerstorfer, Philip and Georgatzis, Konstantinos and Beaumont, Paul and Aragam, Bryon},
  booktitle={International conference on artificial intelligence and statistics},
  pages={1595--1605},
  year={2020},
  organization={Pmlr}
}

@inproceedings{10.1145/3447548.3467297,
author = {Yoo, Jaemin and Soun, Yejun and Park, Yong-chan and Kang, U},
title = {Accurate Multivariate Stock Movement Prediction via Data-Axis Transformer with Multi-Level Contexts},
year = {2021},
publisher = {Association for Computing Machinery},
booktitle = {Proceedings of the 27th ACM SIGKDD Conference on Knowledge Discovery \& Data Mining},
pages = {2037–2045},
numpages = {9},
series = {KDD '21}
}

@inproceedings{qin2017dual,
  title     = {A Dual-Stage Attention-Based Recurrent Neural Network for Time Series Prediction},
  author    = {Qin, Yao and Song, Dongjin and Chen, Haifeng and Cheng, Wei and Jiang, Guofei and Cottrell, Garrison W.},
  booktitle = {Proceedings of the Twenty-Sixth International Joint Conference on
               Artificial Intelligence, {IJCAI-17}},
  pages     = {2627--2633},
  year      = {2017}
}

@inproceedings{10.1145/3159652.3159690,
author = {Hu, Ziniu and Liu, Weiqing and Bian, Jiang and Liu, Xuanzhe and Liu, Tie-Yan},
title = {Listening to Chaotic Whispers: A Deep Learning Framework for News-oriented Stock Trend Prediction},
year = {2018},
publisher = {Association for Computing Machinery},
address = {New York, NY, USA},
booktitle = {Proceedings of the Eleventh ACM International Conference on Web Search and Data Mining},
pages = {261–269},
numpages = {9},
series = {WSDM '18}
}

@inproceedings{li2023pen,
  title={{PEN}: {Prediction-Explanation} Network to Forecast Stock Price Movement with Better Explainability},
  author={Li, Shuqi and Liao, Weiheng and Chen, Yuhan and Yan, Rui},
  booktitle={Proceedings of the AAAI Conference on Artificial Intelligence},
  volume={37},
  number={4},
  pages={5187--5194},
  year={2023}
}

@inproceedings{sawhney2021stock,
  title={Stock Selection via Spatiotemporal Hypergraph Attention Network: A Learning to Rank Approach},
  author={Sawhney, Ramit and Agarwal, Shivam and Wadhwa, Arnav and Derr, Tyler and Shah, Rajiv Ratn},
  booktitle={Proceedings of the AAAI Conference on Artificial Intelligence},
  volume={35},
  number={1},
  pages={497--504},
  year={2021}
}

@inproceedings{xia2024ci,
  title={Ci-sthpan: Pre-trained attention network for stock selection with channel-independent spatio-temporal hypergraph},
  author={Xia, Hongjie and Ao, Huijie and Li, Long and Liu, Yu and Liu, Sen and Ye, Guangnan and Chai, Hongfeng},
  booktitle={Proceedings of the AAAI conference on artificial intelligence},
  volume={38},
  number={8},
  pages={9187--9195},
  year={2024}
}

@inproceedings{li2024master,
  title={{MASTER}: Market-Guided Stock Transformer for Stock Price Forecasting},
  author={Li, Tong and Liu, Zhaoyang and Shen, Yanyan and Wang, Xue and Chen, Haokun and Huang, Sen},
  booktitle={Proceedings of the AAAI Conference on Artificial Intelligence},
  volume={38},
  number={1},
  pages={162--170},
  year={2024}
}

@article{feng2019temporal,
  title={Temporal Relational Ranking for Stock Prediction},
  author={Feng, Fuli and He, Xiangnan and Wang, Xiang and
          Luo, Cheng and Liu, Yiqun and Chua, Tat-Seng},
  journal={ACM Transactions on Information Systems},
  volume={37},
  number={2},
  articleno={27},
  year={2019},
  publisher={Association for Computing Machinery}
}

@article{alkhatib2013stock,
  title={Stock Price Prediction Using K-Nearest Neighbor (kNN) Algorithm},
  author={Alkhatib, Khalid and Najadat, Hassan and Hmeidi, Ismail and Shatnawi, Mohammed K. Ali},
  journal={International Journal of Business, Humanities and Technology},
  volume={3},
  number={3},
  pages={32--44},
  year={2013}
}

@inproceedings{kamble2017short,
  title={Short and Long Term Stock Trend Prediction Using Decision Tree},
  author={Kamble, Rupesh A.},
  booktitle={2017 International Conference on Intelligent Computing and Control Systems (ICICCS)},
  pages={1371--1375},
  year={2017},
  publisher={IEEE}
}

@incollection{zivot2006vector,
  title={Vector Autoregressive Models for Multivariate Time Series},
  author={Zivot, Eric and Wang, Jiahui},
  booktitle={Modeling Financial Time Series with S-PLUS},
  pages={385--429},
  year={2006},
  publisher={Springer},
  address={New York, NY}
}

@inproceedings{nelson2017stock,
  title={Stock Market's Price Movement Prediction with {LSTM} Neural Networks},
  author={Nelson, David M. Q. and Pereira, Adriano C. M. and de Oliveira, Renato A.},
  booktitle={2017 International Joint Conference on Neural Networks (IJCNN)},
  pages={1419--1426},
  year={2017},
  publisher={IEEE}
}

@inproceedings{gong2023rhino,
  title={{Rhino}: Deep Causal Temporal Relationship Learning with History-Dependent Noise},
  author={Gong, Wenbo and Jennings, Joel and Zhang, Cheng and Pawlowski, Nick},
  booktitle={International Conference on Learning Representations},
  year={2023},
}

@misc{araci2019finbert,
  title={{FinBERT}: Financial Sentiment Analysis with Pre-trained Language Models},
  author={Araci, Dogu},
  year={2019},
  eprint={1908.10063},
  archivePrefix={arXiv},
  primaryClass={cs.CL}
}

@misc{yang2020finbert,
  title={{FinBERT}: A Pretrained Language Model
         for Financial Communications},
  author={Yang, Yi and Uy, Mark Christopher Siy
          and Huang, Allen},
  year={2020},
  eprint={2006.08097},
  archivePrefix={arXiv},
  primaryClass={cs.CL},
}

@inproceedings{ariyo2014stock,
  title={Stock price prediction using the ARIMA model},
  author={Ariyo, Adebiyi A and Adewumi, Adewumi O and Ayo, Charles K},
  booktitle={2014 UKSim-AMSS 16th international conference on computer modelling and simulation},
  pages={106--112},
  year={2014},
  organization={IEEE}
}

@inproceedings{wang1996stock,
  title={Stock market trend prediction using ARIMA-based neural networks},
  author={Wang, Jung-Hua and Leu, Jia-Yann},
  booktitle={Proceedings of International Conference on Neural Networks (ICNN'96)},
  volume={4},
  pages={2160--2165},
  year={1996},
  organization={IEEE}
}

@article{adebiyi2014comparison,
  title={Comparison of ARIMA and artificial neural networks models for stock price prediction},
  author={Adebiyi, Ayodele Ariyo and Adewumi, Aderemi Oluyinka and Ayo, Charles Korede},
  journal={Journal of Applied Mathematics},
  volume={2014},
  number={1},
  pages={614342},
  year={2014},
  publisher={Wiley Online Library}
}

@article{herwartz2017stock,
  title={Stock return prediction under GARCH—An empirical assessment},
  author={Herwartz, Helmut},
  journal={International Journal of Forecasting},
  volume={33},
  number={3},
  pages={569--580},
  year={2017},
  publisher={Elsevier}
}

@inproceedings{chen2015lstm,
  title={A LSTM-based method for stock returns prediction: A case study of China stock market},
  author={Chen, Kai and Zhou, Yi and Dai, Fangyan},
  booktitle={2015 IEEE international conference on big data (big data)},
  pages={2823--2824},
  year={2015},
  organization={IEEE}
}

@inproceedings{feng2019b,
  title     = {Enhancing Stock Movement Prediction with Adversarial Training},
  author    = {Feng, Fuli and Chen, Huimin and He, Xiangnan and Ding, Ji and Sun, Maosong and Chua, Tat-Seng},
  booktitle = {Proceedings of the Twenty-Eighth International Joint Conference on Artificial Intelligence, {IJCAI-19}},
  publisher = {International Joint Conferences on Artificial Intelligence Organization},
  editor    = {Sarit Kraus},
  pages     = {5843--5849},
  year      = {2019},
  month     = {8},
}

@inproceedings{3327546.3327618,
author = {Zheng, Xun and Aragam, Bryon and Ravikumar, Pradeep and Xing, Eric P.},
title = {DAGs with NO TEARS: continuous optimization for structure learning},
year = {2018},
publisher = {Curran Associates Inc.},
address = {Red Hook, NY, USA},
booktitle = {Proceedings of the 32nd International Conference on Neural Information Processing Systems},
pages = {9492–9503},
numpages = {12},
location = {Montr{\'e}al, Canada},
series = {NIPS'18}
}

@inproceedings{rahmani2025castor,
  title     = {Causal Temporal Regime Structure Learning},
  author    = {Rahmani, Abdellah and Frossard, Pascal},
  booktitle = {Proceedings of the 28th International Conference on
               Artificial Intelligence and Statistics (AISTATS)},
  series    = {PMLR},
  volume    = {258},
  year      = {2025}
}

@inproceedings{li2020LSTM,
  title     = {Modeling the Stock Relation with Graph Network for Overnight Stock Movement Prediction},
  author    = {Li, Wei and Bao, Ruihan and Harimoto, Keiko and Chen, Deli and Xu, Jingjing and Su, Qi},
  booktitle = {Proceedings of the Twenty-Ninth International Joint Conference on Artificial Intelligence, {IJCAI-20}},
  publisher = {International Joint Conferences on Artificial Intelligence Organization},
  pages     = {4541--4547},
  year      = {2020},
}

@inproceedings{10.1145/3539597.3570427,
  author    = {Huynh, Thanh Trung and Nguyen, Minh Hieu and Nguyen, Thanh Tam and Nguyen, Phi Le and Weidlich, Matthias and Nguyen, Quoc Viet Hung and Aberer, Karl},
  title     = {Efficient Integration of Multi-Order Dynamics and Internal Dynamics in Stock Movement Prediction},
  year      = {2023},
  publisher = {Association for Computing Machinery},
  address   = {New York, NY, USA},
  booktitle = {Proceedings of the Sixteenth ACM International Conference on Web Search and Data Mining},
  pages     = {850--858},
  series    = {WSDM '23}
}

@article{li2023role,
  author    = {Li, Yan and Luo, Lian and Liang, Chao and Ma, Feng},
  title     = {The role of model bias in predicting volatility: evidence from the {US} equity markets},
  journal   = {China Finance Review International},
  year      = {2023},
  volume    = {13},
  number    = {1},
  pages     = {140--155},
  publisher = {Emerald Publishing Limited}
}

@article{starica2005nonstationarities,
  author    = {St{\u{a}}ric{\u{a}}, C{\u{a}}t{\u{a}}lin and Granger, Clive},
  title     = {Nonstationarities in Stock Returns},
  journal   = {The Review of Economics and Statistics},
  year      = {2005},
  volume    = {87},
  number    = {3},
  pages     = {503--522},
  publisher = {MIT Press}
}

@article{munnix2012identifying,
  author    = {M{\"u}nnix, Michael C. and Shimada, Takashi and
               Sch{\"a}fer, Rudi and Leyvraz, Francois and
               Seligman, Thomas H. and Guhr, Thomas and
               Stanley, H. Eugene},
  title     = {Identifying States of a Financial Market},
  journal   = {Scientific Reports},
  year      = {2012},
  volume    = {2},
  articleno = {644}
}

@inproceedings{zhao2023doubleadapt,
  author    = {Zhao, Lifan and Kong, Shuming and Shen, Yanyan},
  title     = {{DoubleAdapt}: A Meta-learning Approach to Incremental Learning for Stock Trend Forecasting},
  booktitle = {Proceedings of the 29th ACM SIGKDD Conference on Knowledge Discovery and Data Mining},
  year      = {2023},
  pages     = {3492--3503},
  publisher = {Association for Computing Machinery},
  address   = {New York, NY, USA},
  series    = {KDD '23}
}

@article{glymour2019review,
  author    = {Glymour, Clark and Zhang, Kun and Spirtes, Peter},
  title     = {Review of Causal Discovery Methods Based on Graphical Models},
  journal   = {Frontiers in Genetics},
  year      = {2019},
  volume    = {10},
  publisher = {Frontiers Media SA}
}

@article{1248547.1248619,
author = {Shimizu, Shohei and Hoyer, Patrik O. and Hyv{\"a}rinen, Aapo and Kerminen, Antti},
title = {A Linear Non-Gaussian Acyclic Model for Causal Discovery},
year = {2006},
publisher = {JMLR.org},
volume = {7},
journal = {J. Mach. Learn. Res.},
month = dec,
pages = {2003–2030},
}

\appendix

\section{Experiment Details}

\subsection{Datasets Details}

As shown in Table~\ref{tab:text_statistics}, the number of financial news texts varies considerably across individual stocks on any given trading day. Nevertheless, on each trading day in all three datasets, the vast majority of stocks are associated with at most 20 financial news texts. Accordingly, we set the truncation threshold to \(M=20\) during encoding, discarding excess texts and applying zero-padding when fewer than 20 texts are available. To improve computational efficiency and reduce noise, we use news headlines instead of full articles.

\begin{table}[h]
\centering
\caption{Descriptive statistics of the daily number of financial news texts per stock across the three datasets.}
\label{tab:text_statistics}

\resizebox{\columnwidth}{!}{%
\begin{tabular}{ccccc}
\toprule
Dataset & Average & Max & Median & percentage($\leq 20$) \\
\midrule
\textbf{ACL18}   & 4.08  & 555 & 2 & 97.24\% \\
\textbf{CMIN-US} & 10.49 & 304 & 4 & 92.33\% \\
\textbf{CMIN-CN} & 5.60  & 145 & 3 & 96.50\% \\
\bottomrule
\end{tabular}%
}
\end{table}

\end{document}